\documentclass[letterpaper]{article} 
\usepackage{aaai2027}  
\usepackage[hyphens]{url}  
\usepackage{graphicx} 
\usepackage{natbib}  
\usepackage{caption} 
\usepackage{booktabs}
\usepackage{multirow}

\title{Personas Encode Attitudes, Demographics Encode Attributes: Probing Language Model Representations of Survey Respondents}
\author{
    Mao Li
}
\affiliations{
    University of Michigan, Ann Arbor\\
    The Chinese University of Hong Kong, Shenzhen\\
    maolee@umich.edu
}

\begin{document}
\maketitle

\begin{abstract}
Researchers ask a large language model to answer a survey as a particular person, giving it either the person's demographic attributes or a narrative persona built from the person's social media posts. Prior work finds models answer more accurately with the persona than with demographic attributes. To understand why, we ask what each makes the model represent. For 895 Ipsos survey respondents with self-reported answers and Twitter accounts, we give Gemma-3-27B their demographic attributes, a persona it wrote from their posts, or both. We train linear probes to decode these answers and attributes from its hidden states. Given the demographic attributes, the probes decode them almost perfectly, whereas the persona leaves them only partially decodable. With the demographic attributes, however, ideology and vote choice reach $0.65$ and $0.62$ balanced accuracy, against $0.50$ by chance. With the persona, by contrast, they rise to $0.74$ and $0.72$. Logistic regressions on the persona's TF-IDF features reach $0.75$ for both, so this information is already in the text. How well the probes decode a respondent's own answer predicts whether the model answers it correctly (AUC $0.66$). The demographic attributes add no detectable gain to the persona for ideology or vote choice. The results replicate with Qwen2.5-7B and with Reddit personas. Under the persona, age and gender still reach $0.59$ and $0.77$, against $0.33$ and $0.50$ by chance, although personas mention age in only 2\% of cases. A classifier on the persona text matches the probes, so the inferred age and gender are already in the persona text. This inference is a privacy risk.
\end{abstract}

\begin{links}
    \link{GitHub}{LiMaoUM/persona-decompose-code}
\end{links}

\section{Introduction}

Large language models now serve as synthetic survey respondents across computational
social science, market research, and survey methodology. To have the model answer as a particular person, researchers describe the person in the prompt, typically in one of two ways. Demographic conditioning provides census-style attributes and instructs the model to answer as, say, a 44-year-old woman from the Midwest
\citep{argyle2023outofone}. Persona conditioning instead provides a narrative profile synthesized from a person's social media history,
describing personality, values, and expressed opinions rather than category
memberships \citep{li2026spirit}. In measured accuracy, persona conditioning predicts a person's survey answers more
faithfully than demographic conditioning
\citep{park2024generative1000,li2026spirit}. Why it does so is not known. Prior work has not answered the question, because it evaluates simulations by their outputs rather than by what the model internally represents about the person.

We approach the question through the model's hidden states, which expose what information each condition makes available about a respondent. Decoding that information lets us say precisely what a persona contributes beyond demographic attributes. We use the linear decoding probe, the standard method for
asking what a representation linearly encodes \citep{alain2017probes,belinkov2022probing}.
We apply it to the same model conditioned four ways: on no profile, on self-reported demographics, on a persona, and on both. Unlike most prior work, we have each respondent's own survey answers, so we can probe the quantities a simulation is meant to reproduce rather than population marginals. \citet{kim2025linear} show that political perspective is linearly decodable from LLM activations. We ask which \emph{condition} makes a specific person's attitudes decodable, whether persona conditioning already contains what demographic conditioning contributes, and whether the encoded information appears in the model's generated answers.

Our contributions are as follows.
\begin{itemize}
\item A probing framework, validated against individual self-reported answers, that establishes an asymmetric double dissociation between the two conditions. Demographic conditioning makes the demographic attributes in its paragraph decodable but leaves political attitudes only weakly above chance. Persona conditioning makes attitudes decodable and recovers demographic attributes only weakly. Per-respondent decodability predicts whether the model's generated answer is correct, and the dissociation replicates across a second model family and platform.
\item Evidence on the source of the attitude information. Vote choice remains decodable from
personas that mention no political leaning, whereas ideology is decodable mainly when
the persona writes the leaning out. Adding demographics to a persona yields no detectable
attitude gain, with statistical equivalence for vote choice under a two one-sided test
(TOST).
\item A privacy risk: personas rarely mention age or gender, yet both can be decoded from the model's hidden states, and a classifier given only the persona text recovers them just as well, so the persona text itself reveals them.
\end{itemize}

\section{Related Work}
\paragraph{LLMs as survey respondents.}
A growing literature uses LLMs to emulate human survey respondents. \citet{argyle2023outofone} argue that a model conditioned on demographic backstories produces response distributions with ``algorithmic fidelity'' to real subgroups, which they call silicon sampling. Related work treats LLMs as economic agents \citep{horton2023homosilicus} and uses them to replicate human-subject studies \citep{aher2023simulate}. Some methods match aggregate distributions through demographic prompting \citep{sun2024randomsilicon} or train models on surveys to predict missing or unasked public opinion \citep{kim2023aiaugmented}. Others condition on richer information about individuals: generative agents \citep{park2023generativeagents}, their
interview-based extension to more than a thousand real people
\citep{park2024generative1000}, and semi-structured personas synthesized from a
respondent's social media posts \citep{li2026spirit}, the method whose
representations we probe here. Critical work documents the limits of demographic conditioning:
persistent misalignment with real groups \citep{santurkar2023whose}, prompt
sensitivity and underestimated response variance \citep{bisbee2024synthetic}, response artifacts that collapse to
uniform answers once corrected \citep{dominguezolmedo2024questioning}, and representativeness distortions \citep{zhou2024chatgptsurveys}. Review and perspective articles discuss the approach and its risks \citep{simmons2023srm,grossmann2023aitransformation}.
We move the question from whether demographic prompts reproduce population aggregates to what persona and demographic conditioning \emph{encode} about an individual, and we validate the answer against each respondent's self-reported answers.

\paragraph{Persona conditioning and role-play.}
Persona-grounded dialogue \citep{zhang2018personachat} and the framing of LLM behavior
as role-play rather than belief \citep{shanahan2023roleplay} motivate a large body of
role-play benchmarks and fidelity metrics
\citep{wang2023rolellm,shao2023characterllm,tseng2024twotales}.
Persona system prompts do not reliably improve performance on objective tasks
\citep{zheng2023personas}, whereas in-context impersonation can help on role-relevant
tasks but may reveal or amplify social biases \citep{salewski2023impersonation}. These studies evaluate fidelity \emph{behaviorally}. We instead assess it \emph{representationally} and at the level of individual attitudes.

\paragraph{Bias, stereotyping, and diversity collapse.}
Demographic prompting tends to flatten within-group variation and amplify stereotypes:
LLMs misportray and homogenize identity groups
\citep{wang2025misportray}, produce caricatured or ``marked'' personas
\citep{cheng2023compost,cheng2023marked}, and exhibit covert and social-identity biases
\citep{hofmann2024dialect,hu2024socialidentity}. The closest prior work \citep{wang2026psii} names a
layer-wise ``diversity collapse'' in which demographic identities become indistinguishable
in upper layers, and re-injects parametric identity vectors to restore diversity.
We propose a different account of this phenomenon. Demographic conditioning encodes individual political attitudes only weakly above chance to begin with, whereas persona conditioning encodes them well above chance. Unlike that work, we validate against individual self-reported answers rather than population marginals.

\paragraph{Probing and interpretability.}
Linear probing measures what is linearly recoverable from a representation
\citep{alain2017probes,hewitt2019structural}. A well-known caveat is that a probe's own capacity can be mistaken for encoding; control tasks and selectivity \citep{hewitt2019control,belinkov2022probing} and causal or amnesic interventions \citep{elazar2021amnesic,ravfogel2020inlp} address it. Other work treats concepts as linear directions \citep{park2024linear,marks2024geometry} usable for reading
and for steering \citep{zou2023repe,rimsky2024caa,arditi2024refusal},
though such directions can be unreliable \citep{tan2024steering}. We use these methods with their safeguards (cross-validated balanced-accuracy probes, selectivity, and a no-information floor). We also find that a difference-in-means decomposition of the persona shift is uninformative, which agrees with the work on steering-vector reliability.
Most directly related, \citet{kim2025linear} show that political perspective is linearly
decodable from and steerable in LLM activations. We differ from that study in four ways: we contrast
\emph{persona} against \emph{demographic} conditioning of the same respondents; we validate decoded attitudes against each respondent's self-reported survey answers; we show that adding demographics to a persona adds no detectable attitude information; and we link decodability to downstream simulation
accuracy. \citet{ball2025latent} probe how 14 large language models encode political party preference in their latent space and find that model-generated survey data fail to reproduce the variance of real responses, especially across demographic subgroups. We instead ask which conditioning text makes the attitude of a specific person decodable from the representation.

\paragraph{Inferring attributes from traces, and privacy.}
Prior work recovers individual attitudes and traits from digital traces: from Facebook records \citep{kosinski2013private,youyou2015computer} and
social media language \citep{schwartz2013personality}, and in political methodology via
network ideal points \citep{barbera2015birds}, text scaling
\citep{laver2003extracting}, and text classifiers \citep{volkova2014inferring}. User-embedding methods learn dense behavioral
representations \citep{pan2019socialuser}, and recent benchmarks build LLM ``digital
twins'' of individuals \citep{toubia2025twin2k500}. On privacy, prior work shows that demographic attributes leak from learned text representations and embeddings
\citep{elazar2018adversarial,coavoux2018privacy,song2020information,pan2020privacy},
that LLMs memorize training data \citep{carlini2021extracting},
and that LLMs can \emph{infer} personal attributes from seemingly benign text \citep{staab2024beyond}. SynthPAI provides a synthetic benchmark for studying this risk \citep{yukhymenko2024synthpai}. Our privacy finding extends this work to synthesized personas. The model's representation of a persona encodes protected attributes (age, gender) that the persona text rarely mentions.


\section{Method}

\paragraph{Terminology.}
Throughout, we distinguish the \emph{condition}, the profile text the model
receives, from the \emph{probe target}, the information we decode from its hidden
states. Demographic conditioning provides a structured paragraph of self-reported categorical attributes. Persona conditioning provides a narrative profile synthesized
from the respondent's posts, which describes personality, values, and expressed
opinions and may incidentally mention demographic attributes. Probe targets are
likewise of two kinds, demographic attributes and survey attitudes. The conditions differ in source (self-report versus behavioral trace), format (categorical versus
narrative), and content scope (fixed attributes versus open-ended description). Our claims concern these differences together, and the controls in the Results separate some of them.

\paragraph{Data.}
We study an Ipsos panel of U.S. respondents matched to their public Twitter accounts,
with self-reported answers to a battery of items spanning demographics, political attitudes, and health. We keep respondents who have both a synthesized persona and demographics, which leaves $N=895$. Personas come from the SPIRIT method \citep{li2026spirit}, which takes only the respondent's posts as input. SPIRIT first synthesizes a semi-structured persona from the posts, with structured attributes such as personality traits and beliefs alongside narrative text, and then uses the persona to answer survey questions. The personas rarely mention demographics: across the 895 personas, age appears in 2\%, a region or state in 2\%, and a gender noun in 19\%. A political leaning, by contrast, appears in 70\% of the personas (628 of 895; Appendix~D). The demographic paragraph of condition D comes from the respondents' own answers in the Ipsos panel. 

\paragraph{Conditions.}
For each respondent we build four prompts that share the survey-reasoning format and differ
only in a profile block. Condition B contains no profile. Condition D contains a demographic paragraph (age, gender, race, income, region). Condition P contains the
persona. Condition DP contains both. Condition B is the same for every respondent, so it serves as a no-information floor.

\paragraph{Representation extraction.}
We run Gemma-3-27B in bfloat16 and record the last-token hidden state at every layer
(63 layers including embeddings, width 5376).  Before analysis, we standardize each hidden dimension to unit variance across all respondents and conditions, using no labels, because a few outlier dimensions would otherwise dominate the geometry.

\paragraph{Probing protocol.}
For every combination of target, condition, and layer (16 evenly spaced layers), we reduce the standardized
representation with PCA (100 components, fit without labels) and fit an
$\ell_2$-regularized logistic regression with balanced class weights under 5-fold
stratified cross-validation. We report balanced accuracy, whose chance level is $1/k$
for $k$ classes, together with macro-AUC, both from out-of-fold predictions. Targets
comprise five demographic attributes (gender, age group, region, race, income; age is split into three groups of equal size) and
five survey items (ideology, 2020 vote choice, 2020 turnout, self-rated health,
political interest). Ordinal items are binarized at a natural cut and missing-data codes
are dropped.

\paragraph{Statistical analysis.}
For each target we select one comparison layer by mean balanced accuracy across conditions, so that no layer is chosen to favor one condition. We use this layer for all three contrasts (P$-$D, DP$-$D, DP$-$P).
We estimate the difference in balanced accuracy with a cluster bootstrap over
respondents (2000 resamples, 95\% confidence interval) and test it with a paired permutation test (2000 permutations).
For every reported contrast, the probe's standardization, the PCA and the logistic
regression are fit inside each training fold (Appendix~C).  Within each contrast type (P$-$D, DP$-$D, DP$-$P)
we Holm-correct across the five survey items, and we report a TOST equivalence test
(margin $\pm 0.03$) for DP$-$P. 

\section{Results}

\subsection{Demographic and Persona Conditioning Make Different Information Decodable}

\begin{figure*}[t]
\centering
\includegraphics[width=\textwidth]{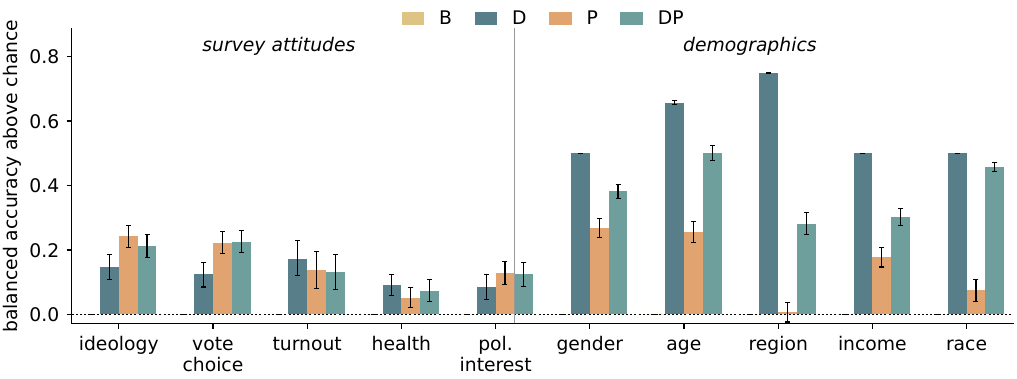}
\caption{Linear decodability of survey attitudes (left of the divider) and demographic attributes (right) under four conditions, reported as comparison-layer balanced accuracy
above chance. Error bars are 95\% cluster-bootstrap confidence intervals over
respondents. Because chance is $1/k$, the maximum possible bar height differs by
target ($+0.50$ for binary targets, $+0.67$ for the three age groups, $+0.75$ for four regions). Demographic conditioning (D) reaches or nearly reaches that ceiling for every attribute in
its paragraph and decodes attitudes only weakly above chance. Persona conditioning (P) makes
political attitudes decodable yet recovers demographics only partially. The no-profile
floor (B) is at chance throughout.}
\label{fig:complementary}
\end{figure*}

The two conditions are dissociated, in that each makes a different kind of information
decodable (Figure~\ref{fig:complementary}).
Demographic conditioning makes the attributes in its paragraph almost perfectly decodable, with
balanced accuracy of $1.00$ for gender, region, race, and income and $0.99$ for age group.  On political attitudes, however, the probes under demographic conditioning decode ideology at $0.65$ and 2020 vote choice at $0.62$ balanced accuracy, only weakly above the $0.50$ chance level.

Under persona conditioning, the pattern reverses. The probes decode ideology at $0.74$ and vote choice at $0.72$, well above demographics. The persona-minus-demographics gap is
$+0.096$ (95\% CI $[0.047, 0.140]$, Holm $p<0.01$) for ideology and $+0.097$
($[0.049, 0.147]$, Holm $p<0.01$) for vote choice. Demographics beat personas on every demographic attribute ($p<0.001$ throughout). The persona's advantage is therefore specific to political attitudes. For self-rated health, 2020 voter turnout, and political interest, the two conditions perform about the same, with no significant difference (Table~\ref{tab:contrasts}).

\begin{figure}[t]
\centering
\includegraphics[width=\columnwidth]{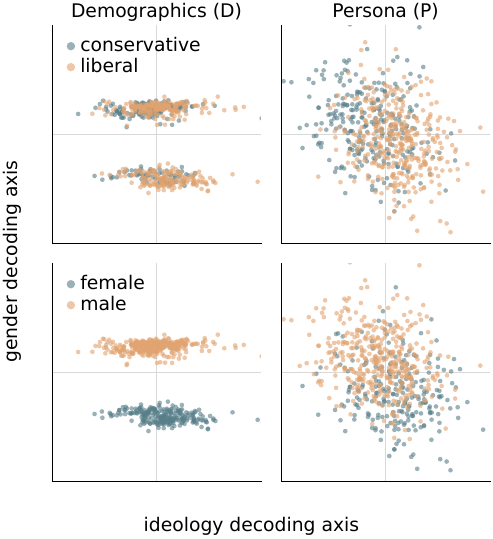}
\caption{Respondents projected onto two concept axes, the cross-validated ideology
decoding direction (horizontal) and gender decoding direction (vertical), computed
out-of-fold within each condition at a mid-network layer. Columns are demographic and
persona conditioning; rows recolor the same points by ideology and by gender. Under demographic conditioning the points form gender bands but no ideology structure. Under persona conditioning ideology organizes the horizontal axis and the gender bands disappear.}
\label{fig:geometry}
\end{figure}

The dissociation is visible in the representation geometry
(Figure~\ref{fig:geometry}). We place respondents on the out-of-fold ideology and gender decoding axes. Under demographic conditioning, they form two gender bands with no structure along the ideology axis. Under persona conditioning, they spread along the ideology axis and the gender bands dissolve.

To test whether this information is already in the text, we trained a logistic regression on TF-IDF features of the persona text. It predicts ideology and vote choice with balanced accuracy of $0.75$ each, so the attitude information that persona conditioning makes decodable is already present in the persona text the model receives. The persona-text classifier matches the persona probe, and a classifier on the five demographic attributes ($0.63$ for ideology and $0.66$ for vote choice) matches the demographic probe. No probe differs significantly from its matching classifier (Table~\ref{tab:baselines}; intervals and tests in Appendix~I).

\begin{table}[t]
\centering
\small
\begin{tabular}{lcc}
\toprule
Predictor & Ideology & Vote choice \\
\midrule
Demographic probe (D) & $0.647$ & $0.625$ \\
Classifier on five demographics & $0.632$ & $0.656$ \\
Persona probe (P) & $0.742$ & $0.722$ \\
Classifier on persona text & $0.748$ & $0.746$ \\
\midrule
Persona text minus demographics & $+0.115^{***}$ & $+0.090^{**}$ \\
\bottomrule
\end{tabular}
\caption{Balanced accuracy of each probe and of a logistic regression trained on the
matching conditioning text, in the same respondents and folds ($n=644$ for ideology,
$713$ for vote choice). No probe differs significantly from its matching classifier.
$^{**}p<0.01$, $^{***}p<0.001$.}
\label{tab:baselines}
\end{table}

\subsection{Adding Demographic Attributes to a Persona Does Not Improve Attitude Decoding}

\begin{table}[t]
\centering
\small
\begin{tabular}{lcccc}
\toprule
Item & P$-$D & DP$-$D & DP$-$P & DP$\!=\!$P? \\
\midrule
ideology       & $+0.096^{**}$ & $+0.066^{*}$ & $-0.030$ & ns \\
vote choice    & $+0.097^{**}$ & $+0.101^{**}$ & $+0.004$ & equiv \\
pol.\ interest & $+0.045$ & $+0.040$ & $-0.006$ & ns \\
turnout        & $-0.035$ & $-0.040$ & $-0.005$ & ns \\
health         & $-0.038$ & $-0.017$ & $+0.022$ & ns \\
\bottomrule
\end{tabular}
\caption{Differences in comparison-layer balanced accuracy between conditions (paired cluster
bootstrap; significance is Holm-adjusted within each contrast family across the five
survey items). $^{*}p<0.05$, $^{**}p<0.01$. The last column is a TOST
equivalence test for DP$-$P at a $\pm 0.03$ margin: ``equiv'' = difference within $\pm 0.03$; ``ns'' = not significant, may exceed $\pm 0.03$.}
\label{tab:contrasts}
\end{table}

Adding the persona to demographics improves attitude decoding, but adding demographics
to the persona does not (Table~\ref{tab:contrasts}). For political attitudes, the persona beats demographics
(P$-$D: ideology $+0.096$, vote choice $+0.097$, both Holm-adjusted $p<0.01$) and the
combination beats demographics (DP$-$D: ideology $+0.066$, $p=0.024$; vote choice
$+0.101$, $p<0.01$). Adding demographics to the persona yields no significant gain on
any item (DP$-$P). We then test whether DP and P are equivalent, with a two one-sided test (TOST) at a $\pm 0.03$ balanced-accuracy margin. For vote choice, DP and P differ by less than $\pm 0.03$, so they are equivalent. For ideology, the difference is not significant but may exceed $\pm 0.03$, so equivalence is not shown.

Demographics therefore cannot replace the persona, because the persona encodes attitudes demographics lack.  Conversely, for the two political attitudes we tested, vote choice and ideology, the persona makes the respondent's demographic attributes largely redundant. Demographic attributes,
however, remain only partially recoverable from the persona.

\subsection{Vote Choice Remains Decodable from Personas That Mention No Political Leaning}

Personas are synthesized from a person's political posts, and 70\% of them mention a
political leaning, so the probe might decode an attitude only because the persona writes
it out. To test this, we split the personas by whether they mention a leaning
(Appendix~D), trained and evaluated the probes within each group, and took the best of
layers 18, 22 and 26 for each. Among the 267 personas that mention no leaning, the probe
decoded ideology at chance, with balanced accuracy of $0.505$ (95\% CI $[0.43, 0.58]$,
$n=152$). In the same personas, the probe decoded vote choice above chance, at $0.60$
($[0.52, 0.68]$, $n=187$). Among the 628 personas that mention a leaning, the probe
decoded ideology at $0.755$ ($n=492$) and vote choice at $0.754$ ($n=526$).

The ideology information is therefore concentrated in personas that write out a leaning.
Vote choice, by contrast, remains decodable in personas that mention no leaning. We attribute this vote-choice information to persona \emph{synthesis}. The model that writes the
persona from a person's posts infers vote-relevant content from the posts' topics and
writing style, and the representation conditioned on the persona then encodes it.

\subsection{Decodability Across Layers and a Geometric Decomposition}

\begin{figure*}[t]
\centering
\includegraphics[width=\textwidth]{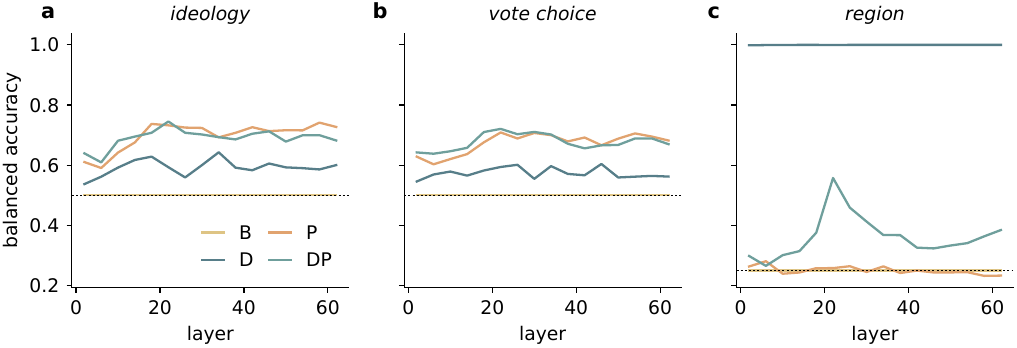}
\caption{Balanced accuracy by layer. Persona conditioning (P) encodes ideology and vote
choice above demographic conditioning (D) at every layer, while a demographic attribute such as region shows the opposite ordering.}
\label{fig:layers}
\end{figure*}

With the same probe as the reported contrasts, the persona-minus-demographics difference
(P$-$D) is positive at all 16 layers we probed (Appendix~C), from $0.06$ to $0.13$ for ideology and
from $0.04$ to $0.13$ for vote choice, so the contrast does not depend on which layer is
selected. Figure~\ref{fig:layers} shows the layer curves from a PCA fit on all respondents. Under persona conditioning, attitude information rises through the lower-middle layers and peaks in the middle layers. Under demographic conditioning, demographic attributes are decodable from the early layers on and stay high. 

Before turning to probes, we tested whether a simple geometric decomposition explains what the persona adds. If it did, the persona-induced shift $v_{\mathrm{sp}}=h_P-h_B$ would split into a part
aligned with the demographic shift $v_{\mathrm{demo}}=h_D-h_B$ and an orthogonal
residual that contains the extra persona information. The decomposition is uninformative
here. At every layer, the residual fraction equals its value when persona and demographic shifts are paired across random respondents (mean $0.88$ against $0.88$ after standardization, and $0.83$ against $0.83$ before it). The persona shift is therefore no more aligned with a respondent's own demographic shift than with a random respondent's. Probing succeeds where the geometric decomposition fails because probing asks directly what is decodable rather than assuming that the two contributions combine as orthogonal vectors. Recent work on the reliability of difference-based directions reaches a similar caution \citep{tan2024steering}.

\subsection{Representational Decodability Predicts Simulation Accuracy}

The probe measures what the representation encodes, while the simulated survey answers show what the model says. To connect them, for each respondent and item we take the
persona probe's out-of-fold predicted probability of the true answer, a measure of how
strongly that answer is encoded, and ask whether it predicts whether the model, given the persona, answered correctly. Across the political items, decodability predicts
behavioral correctness with AUC $0.66$ (95\% CI $[0.63, 0.69]$; bootstrap clustered
over respondents). The relationship is strongest for vote choice, where respondents in the top third by decodability are answered correctly $45$ percentage points more often than those in the bottom third. The generated answers come from the same Gemma-3-27B run whose persona
representations we probe, and the same model also synthesized the personas. Because the
probe score and the generated answer both come from this model conditioned on the same
persona, we interpret the result as an association rather than a causal effect. 
The relationship holds both among respondents whose personas mention no political
leaning (AUC $0.75$, 95\% CI $[0.67, 0.82]$) and among those whose personas mention one
($0.62$, $[0.58, 0.66]$). A
causal test would require steering or ablating the decoded direction during generation,
which we leave to future work.

\subsection{Prompt Length Does Not Explain Attitude Decoding}

Persona prompts are longer, so attitude decoding might follow prompt length. We ran three checks to rule out this possibility. First, a probe given only the persona prompt length decodes ideology at $0.58$ balanced accuracy, near chance, against $0.73$ from the representation at layer 20. Second, when we regress every representation dimension on persona length and probe the residuals, decoding falls by at most $0.013$ across all items. Third, the same representation that decodes attitudes does not decode region or fully recover the other demographics it was never given. 

\subsection{Robustness Across Model and Platform}

\begin{table}[t]
\centering
\small
\begin{tabular}{llccc}
\toprule
 & & Gemma & Qwen & Gemma \\
Contrast & Item & Twitter & Twitter & Reddit \\
\midrule
\multirow{2}{*}{P$-$D}
 & ideology    & $+.096^{**}$ & $+.107^{**}$ & $+.138^{**}$ \\
 & vote choice & $+.097^{**}$ & $+.114^{**}$ & $+.098^{*}$ \\
\midrule
\multirow{2}{*}{DP$-$D}
 & ideology    & $+.066^{*}$ & $+.101^{**}$ & $+.157^{**}$ \\
 & vote choice & $+.101^{**}$ & $+.121^{**}$ & $+.083^{*}$ \\
\midrule
\multirow{2}{*}{DP$-$P}
 & ideology    & $-.030$ & $-.006$ & $+.019$ \\
 & vote choice & $+.004$ & $+.007$ & $-.014$ \\
\bottomrule
\end{tabular}
\caption{Replication across model family (Gemma-3-27B and Qwen2.5-7B) and platform
(Twitter and Reddit): differences in comparison-layer balanced accuracy (leakage-free
probes; Holm-adjusted significance). The dissociation (P exceeds D) and the pattern in which DP exceeds D while DP$-$P is
non-significant hold in all three settings. $^{*}p<0.05$, $^{**}p<0.01$; unmarked entries are not significant at
$0.05$.}
\label{tab:replication}
\end{table}

We test robustness with a second model and a second platform (Table~\ref{tab:replication}). To vary the model, we
re-encode the same Twitter prompts with Qwen2.5-7B-Instruct, changing only the model.
To vary the platform, we repeat every step on Gemma-3-27B using personas
synthesized from the same respondents' Reddit histories ($N=757$). The three contrasts hold in all three settings. Personas decode ideology and vote choice above demographics (P$-$D, Holm-adjusted $p<0.05$ throughout and $p<0.01$ in five of six cells). Adding the persona to demographics improves attitude decoding (DP$-$D, Holm-adjusted $p<0.05$ throughout). Adding demographics to the persona does not (DP$-$P non-significant for the political items everywhere). Because the contrasts hold for the same respondents under a different model family and a different platform, they are not artifacts of a particular model or platform.
Appendix~A adds two further model families, Mistral-7B-v0.3 and OLMo-2-7B. In both, P$-$D is positive and significant for ideology and vote choice (differences $+0.10$ to $+0.17$, Holm $p<0.01$) and DP$-$P is non-significant, so the pattern holds in four model families in total.

\subsection{Persona Conditioning Encodes Age and Gender}

\begin{figure}[t]
\centering
\includegraphics[width=\columnwidth]{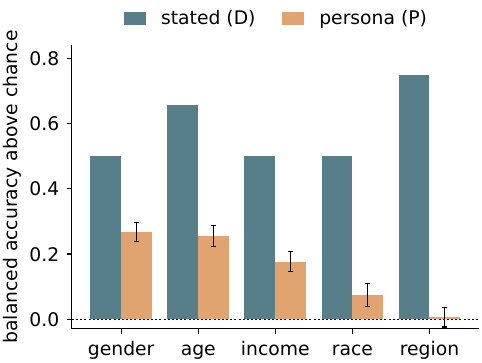}
\caption{Demographic attributes decoded from the persona representation (P), which is
conditioned on a persona but no demographic profile, against explicit demographic
conditioning (D). Personas encode age and gender, income partially and race weakly, but not region.}
\label{fig:leakage}
\end{figure}

Earlier work shows that demographic attributes can be inferred from a person's text \citep{kosinski2013private,schwartz2013personality,staab2024beyond}. Conditioning on a persona exposes some attributes the persona never mentions. Although personas mention age in
only 2\% of cases, age is decodable from the persona representation at $+0.26$ balanced
accuracy above chance (balanced accuracy $0.59$ against a $0.33$ chance for three age groups), gender at $+0.27$ ($0.77$ vs $0.50$), and income partially. Region, mentioned about as rarely, is not decodable, as expected if it is neither mentioned nor inferable
from these traces (Figure~\ref{fig:leakage}). To locate where this information comes from, we trained a
plain TF-IDF text classifier on the persona text. It matches or exceeds the
representation on gender and income and is comparable on age (gender $0.80$ vs $0.77$,
income $0.72$ vs $0.68$, age $0.56$ vs $0.59$ balanced accuracy).
This places the leaked attributes in the generated persona text itself, and not only in the hidden state. The model that synthesized the persona inferred these attributes from writing style and topic, and the representation reflects that text. A persona does not need to mention a protected attribute to encode it,
and the attribute is recoverable from the persona text itself as well as from the raw posts.

Demographic conditioning also encodes attributes its paragraph does not mention.
We probed nine attributes the D paragraph never mentions and found all nine decodable above chance under demographic conditioning, with D exceeding P on every one: education ($+0.25$ above chance vs $+0.19$ under P), marital status ($+0.23$ vs
$+0.15$), employment ($+0.19$ vs $+0.11$), homeownership ($+0.18$ vs $+0.12$), and
five household and residence attributes (Appendix~G). Conditioning on five attributes
thus adds correlated socio-demographic attributes, presumably because they go together in the population: a 70-year-old is likely retired, and income and age predict homeownership. Both conditions therefore encode attributes they were never given: beliefs from a persona's described behavior, life circumstances from a demographic paragraph's categories.

\section{Discussion}

Part of the reason persona conditioning beats demographic conditioning at predicting
individual survey answers is that the persona text contains political attitude
information that the demographic paragraph lacks. Under persona conditioning, the model's hidden states encode that information in linearly decodable form. Demographics describe a person's social categories, and personas describe what that person appears to think. The two conditions are dissociated, since each makes a different kind of information decodable. For the two political attitudes we tested, vote choice and ideology, a persona makes demographics largely redundant, but demographics do not make a persona redundant.

\citet{wang2026psii} explain why demographic simulations give overly similar answers: identities separate in the middle layers and merge in the upper layers, so they add identity back into the hidden states. For attitudes specifically, we propose a different explanation. Under demographic conditioning, ideology decodability is low at every layer (balanced accuracy $0.54$--$0.65$); it does not rise in the middle layers and fall later.  In addition, the model answers correctly more often when its persona representation strongly encodes the respondent's true answer.

\paragraph{Limitations.}
Because personas are synthesized from political social media behavior, they contain attitude information. Our results may therefore not generalize to populations whose posts are less political. We study a single U.S. panel.  Absolute decoding levels are measured at a best layer selected post hoc for each target and may therefore be optimistic. Our tests compare conditions at one comparison layer per target, chosen the same way for every condition, rather than relying on absolute accuracies. Finally, self-reported demographics are information that deployments do not have, which makes the persona's practical advantage if anything
larger than reported.

\paragraph{Conclusion.}
Asking what a language model encodes about each respondent, rather than only how accurate its answers are, shows that demographics and personas provide different information.
We also show that part of the reason narrative personas predict attitudes better is that their text contains attitude information, which the model's hidden states encode
in linearly decodable form. With the same probes, we also find a privacy risk. We argue that probing hidden states is a practical tool for understanding, and for auditing, human simulation with language models.

\section*{Ethical Statement}
\paragraph{Data availability.}
We use a proprietary Ipsos panel linked to public social media accounts. The linked data cannot be redistributed. We release the analysis code and aggregate result tables at
\url{https://github.com/LiMaoUM/persona-decompose-code}. We will not release the synthesized personas or the per-respondent hidden states, because they are privacy-sensitive. The table that links survey answers to accounts is kept under access control and is not distributed.

\paragraph{Review and consent.}
The University of Michigan Institutional Review Board reviewed the study (determination
HUM00259279). Respondents consented to the linkage of their survey answers with their
public social media accounts. We report aggregate statistics only and make no attribute
inferences about identifiable individuals. 

\paragraph{Dual use.}
The probes we use to audit a simulation can also be used to infer attributes. The same probe that measures what a persona encodes can extract protected attributes from persona representations at scale.  Mitigations worth pursuing include adversarial removal of demographic
directions from persona representations, access control on hidden states, and not
persisting personas built from identifiable accounts.

\bibliography{refs}
\appendix
\providecommand{\mainref}[1]{\ref{#1}}
\setcounter{topnumber}{3}
\setcounter{totalnumber}{4}
\renewcommand{\topfraction}{0.85}

\section{Full Probe Results for Every Cell}
Tables~\ref{tab:abs-gemma27b-twitter-std}--\ref{tab:abs-olmo2-7b-twitter} report, for
each model--platform cell, the best-layer balanced accuracy of every probe target
under all four conditioning regimes with 95\% cluster-bootstrap confidence intervals;
Table~\ref{tab:con-all} collects every condition contrast in every cell with
Holm-adjusted permutation significance and, for DP$-$P, the TOST equivalence verdict.
The main text reports a subset of these numbers; nothing is omitted here. Ordinal
targets are binarized at the natural cut named in the row label (race is white vs.\
non-white, income is above vs.\ below the \$75{,}000 band boundary, health is
very good or better vs.\ good or worse). Note that the D column of the demographic rows is a
stated-information ceiling, the validity check of the main text: the D prompt states
those five attributes, so their near-perfect decodability confirms the probe recovers
available information rather than constituting a finding. The substantive cells are
those where the prompt does not state the target.

Two regularities across cells are worth noting. First, in every cell the persona
recovers stated demographics only partially even under DP, where they are present in
the prompt (e.g., gender under DP ranges $0.88$--$0.96$ across cells, never $1.00$):
appending a long narrative dilutes the stated attributes in the last-token state.
Second, region is the least persona-recoverable attribute in all five cells (P
between $0.24$ and $0.28$ against a $0.25$ chance), consistent with location being
neither stated in personas nor reliably inferable from these traces.

\begin{table*}[t]
\centering\small
\begin{tabular}{lcccc}
\toprule
Target & B & D & P & DP \\
\midrule
ideology & $0.50$ {\scriptsize $[0.50,0.50]$} & $0.65$ {\scriptsize $[0.61,0.69]$} & $0.74$ {\scriptsize $[0.71,0.77]$} & $0.71$ {\scriptsize $[0.68,0.75]$} \\
2020 vote choice & $0.50$ {\scriptsize $[0.50,0.50]$} & $0.62$ {\scriptsize $[0.58,0.66]$} & $0.72$ {\scriptsize $[0.69,0.76]$} & $0.73$ {\scriptsize $[0.69,0.76]$} \\
2020 turnout & $0.50$ {\scriptsize $[0.50,0.50]$} & $0.67$ {\scriptsize $[0.62,0.73]$} & $0.64$ {\scriptsize $[0.58,0.69]$} & $0.63$ {\scriptsize $[0.58,0.68]$} \\
self-rated health & $0.50$ {\scriptsize $[0.50,0.50]$} & $0.59$ {\scriptsize $[0.56,0.62]$} & $0.55$ {\scriptsize $[0.52,0.58]$} & $0.57$ {\scriptsize $[0.54,0.61]$} \\
political interest & $0.50$ {\scriptsize $[0.50,0.50]$} & $0.58$ {\scriptsize $[0.55,0.62]$} & $0.63$ {\scriptsize $[0.59,0.67]$} & $0.62$ {\scriptsize $[0.59,0.66]$} \\
gender & $0.50$ {\scriptsize $[0.50,0.50]$} & $1.00$ {\scriptsize $[1.00,1.00]$} & $0.77$ {\scriptsize $[0.74,0.80]$} & $0.88$ {\scriptsize $[0.86,0.90]$} \\
age group & $0.33$ {\scriptsize $[0.33,0.33]$} & $0.99$ {\scriptsize $[0.98,1.00]$} & $0.59$ {\scriptsize $[0.56,0.62]$} & $0.83$ {\scriptsize $[0.81,0.86]$} \\
region & $0.25$ {\scriptsize $[0.25,0.25]$} & $1.00$ {\scriptsize $[1.00,1.00]$} & $0.26$ {\scriptsize $[0.23,0.29]$} & $0.53$ {\scriptsize $[0.50,0.57]$} \\
race (white) & $0.50$ {\scriptsize $[0.50,0.50]$} & $1.00$ {\scriptsize $[1.00,1.00]$} & $0.58$ {\scriptsize $[0.54,0.61]$} & $0.96$ {\scriptsize $[0.94,0.97]$} \\
income (high) & $0.50$ {\scriptsize $[0.50,0.50]$} & $1.00$ {\scriptsize $[1.00,1.00]$} & $0.68$ {\scriptsize $[0.65,0.71]$} & $0.80$ {\scriptsize $[0.77,0.83]$} \\
\bottomrule
\end{tabular}
\caption{Best-layer balanced accuracy (95\% cluster-bootstrap CI) for every probe
target under all four conditioning regimes: Gemma-3-27B / Twitter (main).}
\label{tab:abs-gemma27b-twitter-std}
\end{table*}


\begin{table*}[t]
\centering\small
\begin{tabular}{lcccc}
\toprule
Target & B & D & P & DP \\
\midrule
ideology & $0.50$ {\scriptsize $[0.50,0.50]$} & $0.61$ {\scriptsize $[0.57,0.65]$} & $0.72$ {\scriptsize $[0.69,0.75]$} & $0.71$ {\scriptsize $[0.68,0.75]$} \\
2020 vote choice & $0.50$ {\scriptsize $[0.50,0.50]$} & $0.59$ {\scriptsize $[0.56,0.63]$} & $0.71$ {\scriptsize $[0.67,0.74]$} & $0.71$ {\scriptsize $[0.68,0.75]$} \\
2020 turnout & $0.50$ {\scriptsize $[0.50,0.50]$} & $0.63$ {\scriptsize $[0.58,0.69]$} & $0.66$ {\scriptsize $[0.60,0.71]$} & $0.67$ {\scriptsize $[0.61,0.72]$} \\
self-rated health & $0.50$ {\scriptsize $[0.50,0.50]$} & $0.60$ {\scriptsize $[0.57,0.63]$} & $0.55$ {\scriptsize $[0.51,0.58]$} & $0.56$ {\scriptsize $[0.53,0.59]$} \\
political interest & $0.50$ {\scriptsize $[0.50,0.50]$} & $0.58$ {\scriptsize $[0.55,0.62]$} & $0.63$ {\scriptsize $[0.60,0.67]$} & $0.61$ {\scriptsize $[0.58,0.65]$} \\
gender & $0.50$ {\scriptsize $[0.50,0.50]$} & $1.00$ {\scriptsize $[1.00,1.00]$} & $0.71$ {\scriptsize $[0.68,0.74]$} & $0.89$ {\scriptsize $[0.87,0.91]$} \\
age group & $0.33$ {\scriptsize $[0.33,0.33]$} & $0.99$ {\scriptsize $[0.98,0.99]$} & $0.52$ {\scriptsize $[0.49,0.55]$} & $0.58$ {\scriptsize $[0.55,0.61]$} \\
region & $0.25$ {\scriptsize $[0.25,0.25]$} & $1.00$ {\scriptsize $[1.00,1.00]$} & $0.27$ {\scriptsize $[0.24,0.30]$} & $0.42$ {\scriptsize $[0.39,0.45]$} \\
race (white) & $0.50$ {\scriptsize $[0.50,0.50]$} & $1.00$ {\scriptsize $[1.00,1.00]$} & $0.60$ {\scriptsize $[0.57,0.64]$} & $0.72$ {\scriptsize $[0.69,0.75]$} \\
income (high) & $0.50$ {\scriptsize $[0.50,0.50]$} & $1.00$ {\scriptsize $[1.00,1.00]$} & $0.67$ {\scriptsize $[0.64,0.70]$} & $0.70$ {\scriptsize $[0.67,0.73]$} \\
\bottomrule
\end{tabular}
\caption{Best-layer balanced accuracy (95\% cluster-bootstrap CI) for every probe
target under all four conditioning regimes: Qwen2.5-7B / Twitter.}
\label{tab:abs-qwen7b-twitter}
\end{table*}


\begin{table*}[t]
\centering\small
\begin{tabular}{lcccc}
\toprule
Target & B & D & P & DP \\
\midrule
ideology & $0.50$ {\scriptsize $[0.50,0.50]$} & $0.52$ {\scriptsize $[0.48,0.57]$} & $0.66$ {\scriptsize $[0.62,0.71]$} & $0.68$ {\scriptsize $[0.63,0.73]$} \\
2020 vote choice & $0.50$ {\scriptsize $[0.50,0.50]$} & $0.52$ {\scriptsize $[0.48,0.57]$} & $0.62$ {\scriptsize $[0.58,0.67]$} & $0.61$ {\scriptsize $[0.56,0.66]$} \\
2020 turnout & $0.50$ {\scriptsize $[0.50,0.50]$} & $0.61$ {\scriptsize $[0.55,0.66]$} & $0.55$ {\scriptsize $[0.50,0.61]$} & $0.63$ {\scriptsize $[0.57,0.69]$} \\
self-rated health & $0.50$ {\scriptsize $[0.50,0.50]$} & $0.56$ {\scriptsize $[0.53,0.60]$} & $0.51$ {\scriptsize $[0.48,0.55]$} & $0.54$ {\scriptsize $[0.50,0.57]$} \\
political interest & $0.50$ {\scriptsize $[0.50,0.50]$} & $0.53$ {\scriptsize $[0.50,0.58]$} & $0.59$ {\scriptsize $[0.55,0.62]$} & $0.61$ {\scriptsize $[0.57,0.65]$} \\
gender & $0.50$ {\scriptsize $[0.50,0.50]$} & $1.00$ {\scriptsize $[1.00,1.00]$} & $0.83$ {\scriptsize $[0.80,0.86]$} & $0.89$ {\scriptsize $[0.86,0.91]$} \\
age group & $0.33$ {\scriptsize $[0.33,0.33]$} & $0.95$ {\scriptsize $[0.94,0.97]$} & $0.54$ {\scriptsize $[0.50,0.57]$} & $0.71$ {\scriptsize $[0.68,0.74]$} \\
region & $0.25$ {\scriptsize $[0.25,0.25]$} & $1.00$ {\scriptsize $[1.00,1.00]$} & $0.24$ {\scriptsize $[0.21,0.27]$} & $0.49$ {\scriptsize $[0.45,0.52]$} \\
race (white) & $0.50$ {\scriptsize $[0.50,0.50]$} & $1.00$ {\scriptsize $[1.00,1.00]$} & $0.57$ {\scriptsize $[0.54,0.61]$} & $0.94$ {\scriptsize $[0.92,0.96]$} \\
income (high) & $0.50$ {\scriptsize $[0.50,0.50]$} & $1.00$ {\scriptsize $[1.00,1.00]$} & $0.62$ {\scriptsize $[0.59,0.66]$} & $0.77$ {\scriptsize $[0.74,0.80]$} \\
\bottomrule
\end{tabular}
\caption{Best-layer balanced accuracy (95\% cluster-bootstrap CI) for every probe
target under all four conditioning regimes: Gemma-3-27B / Reddit.}
\label{tab:abs-gemma27b-reddit}
\end{table*}


\begin{table*}[t]
\centering\small
\begin{tabular}{lcccc}
\toprule
Target & B & D & P & DP \\
\midrule
ideology & $0.50$ {\scriptsize $[0.50,0.50]$} & $0.62$ {\scriptsize $[0.58,0.65]$} & $0.74$ {\scriptsize $[0.70,0.78]$} & $0.73$ {\scriptsize $[0.69,0.76]$} \\
2020 vote choice & $0.50$ {\scriptsize $[0.50,0.50]$} & $0.59$ {\scriptsize $[0.55,0.63]$} & $0.69$ {\scriptsize $[0.66,0.73]$} & $0.71$ {\scriptsize $[0.68,0.75]$} \\
2020 turnout & $0.50$ {\scriptsize $[0.50,0.50]$} & $0.69$ {\scriptsize $[0.64,0.75]$} & $0.62$ {\scriptsize $[0.57,0.68]$} & $0.67$ {\scriptsize $[0.61,0.72]$} \\
self-rated health & $0.50$ {\scriptsize $[0.50,0.50]$} & $0.57$ {\scriptsize $[0.54,0.61]$} & $0.57$ {\scriptsize $[0.54,0.61]$} & $0.58$ {\scriptsize $[0.55,0.61]$} \\
political interest & $0.50$ {\scriptsize $[0.50,0.50]$} & $0.57$ {\scriptsize $[0.53,0.60]$} & $0.63$ {\scriptsize $[0.59,0.67]$} & $0.61$ {\scriptsize $[0.57,0.64]$} \\
gender & $0.50$ {\scriptsize $[0.50,0.50]$} & $1.00$ {\scriptsize $[1.00,1.00]$} & $0.79$ {\scriptsize $[0.76,0.81]$} & $0.96$ {\scriptsize $[0.94,0.97]$} \\
age group & $0.33$ {\scriptsize $[0.33,0.33]$} & $0.98$ {\scriptsize $[0.97,0.98]$} & $0.56$ {\scriptsize $[0.53,0.59]$} & $0.62$ {\scriptsize $[0.59,0.65]$} \\
region & $0.25$ {\scriptsize $[0.25,0.25]$} & $1.00$ {\scriptsize $[1.00,1.00]$} & $0.28$ {\scriptsize $[0.25,0.31]$} & $0.35$ {\scriptsize $[0.32,0.38]$} \\
race (white) & $0.50$ {\scriptsize $[0.50,0.50]$} & $1.00$ {\scriptsize $[1.00,1.00]$} & $0.59$ {\scriptsize $[0.56,0.63]$} & $0.69$ {\scriptsize $[0.66,0.73]$} \\
income (high) & $0.50$ {\scriptsize $[0.50,0.50]$} & $1.00$ {\scriptsize $[1.00,1.00]$} & $0.70$ {\scriptsize $[0.67,0.73]$} & $0.74$ {\scriptsize $[0.71,0.77]$} \\
\bottomrule
\end{tabular}
\caption{Best-layer balanced accuracy (95\% cluster-bootstrap CI) for every probe
target under all four conditioning regimes: Mistral-7B-v0.3 / Twitter.}
\label{tab:abs-mistral7b-twitter}
\end{table*}


\begin{table*}[t]
\centering\small
\begin{tabular}{lcccc}
\toprule
Target & B & D & P & DP \\
\midrule
ideology & $0.50$ {\scriptsize $[0.50,0.50]$} & $0.61$ {\scriptsize $[0.57,0.64]$} & $0.77$ {\scriptsize $[0.74,0.81]$} & $0.76$ {\scriptsize $[0.73,0.79]$} \\
2020 vote choice & $0.50$ {\scriptsize $[0.50,0.50]$} & $0.61$ {\scriptsize $[0.57,0.65]$} & $0.75$ {\scriptsize $[0.72,0.78]$} & $0.73$ {\scriptsize $[0.70,0.77]$} \\
2020 turnout & $0.50$ {\scriptsize $[0.50,0.50]$} & $0.63$ {\scriptsize $[0.57,0.68]$} & $0.61$ {\scriptsize $[0.56,0.67]$} & $0.63$ {\scriptsize $[0.57,0.68]$} \\
self-rated health & $0.50$ {\scriptsize $[0.50,0.50]$} & $0.59$ {\scriptsize $[0.55,0.62]$} & $0.56$ {\scriptsize $[0.53,0.59]$} & $0.58$ {\scriptsize $[0.55,0.61]$} \\
political interest & $0.50$ {\scriptsize $[0.50,0.50]$} & $0.59$ {\scriptsize $[0.55,0.62]$} & $0.64$ {\scriptsize $[0.60,0.68]$} & $0.65$ {\scriptsize $[0.61,0.69]$} \\
gender & $0.50$ {\scriptsize $[0.50,0.50]$} & $1.00$ {\scriptsize $[1.00,1.00]$} & $0.77$ {\scriptsize $[0.75,0.80]$} & $0.92$ {\scriptsize $[0.90,0.94]$} \\
age group & $0.33$ {\scriptsize $[0.33,0.33]$} & $1.00$ {\scriptsize $[0.99,1.00]$} & $0.57$ {\scriptsize $[0.54,0.60]$} & $0.69$ {\scriptsize $[0.66,0.72]$} \\
region & $0.25$ {\scriptsize $[0.25,0.25]$} & $1.00$ {\scriptsize $[1.00,1.00]$} & $0.27$ {\scriptsize $[0.24,0.30]$} & $0.38$ {\scriptsize $[0.35,0.42]$} \\
race (white) & $0.50$ {\scriptsize $[0.50,0.50]$} & $1.00$ {\scriptsize $[1.00,1.00]$} & $0.58$ {\scriptsize $[0.54,0.61]$} & $0.76$ {\scriptsize $[0.73,0.79]$} \\
income (high) & $0.50$ {\scriptsize $[0.50,0.50]$} & $1.00$ {\scriptsize $[1.00,1.00]$} & $0.70$ {\scriptsize $[0.67,0.73]$} & $0.76$ {\scriptsize $[0.73,0.79]$} \\
\bottomrule
\end{tabular}
\caption{Best-layer balanced accuracy (95\% cluster-bootstrap CI) for every probe
target under all four conditioning regimes: OLMo-2-7B / Twitter.}
\label{tab:abs-olmo2-7b-twitter}
\end{table*}


\begin{table*}[t]
\centering\small
\begin{tabular}{llccccc}
\toprule
Target & Contrast & Gemma/Tw & Qwen/Tw & Gemma/Rd & Mistral/Tw & OLMo/Tw \\
\midrule
ideology & P-D & $+0.096^{**}$ & $+0.107^{**}$ & $+0.138^{**}$ & $+0.124^{**}$ & $+0.168^{**}$ \\
 & DP-D & $+0.066^{*}$ & $+0.101^{**}$ & $+0.157^{**}$ & $+0.112^{**}$ & $+0.155^{**}$ \\
 & DP-P & $-0.030$ & $-0.006$ & $+0.019$ & $-0.013$ & $-0.013$ \\
\addlinespace[2pt]
2020 vote choice & P-D & $+0.097^{**}$ & $+0.114^{**}$ & $+0.098^{*}$ & $+0.099^{**}$ & $+0.136^{**}$ \\
 & DP-D & $+0.101^{**}$ & $+0.121^{**}$ & $+0.083^{*}$ & $+0.122^{**}$ & $+0.121^{**}$ \\
 & DP-P & $+0.004$ \scriptsize(eq) & $+0.007$ & $-0.014$ & $+0.024$ & $-0.015$ \\
\addlinespace[2pt]
2020 turnout & P-D & $-0.035$ & $+0.024$ & $-0.055$ & $-0.068$ & $-0.015$ \\
 & DP-D & $-0.040$ & $+0.034$ & $+0.023$ & $-0.022$ & $+0.001$ \\
 & DP-P & $-0.005$ & $+0.011$ & $+0.078$ & $+0.045$ & $+0.015$ \\
\addlinespace[2pt]
self-rated health & P-D & $-0.038$ & $-0.051$ & $-0.052$ & $+0.001$ & $-0.026$ \\
 & DP-D & $-0.017$ & $-0.036$ & $-0.030$ & $+0.008$ & $-0.005$ \\
 & DP-P & $+0.022$ & $+0.015$ & $+0.022$ & $+0.008$ & $+0.021$ \\
\addlinespace[2pt]
political interest & P-D & $+0.045$ & $+0.048$ & $+0.053$ & $+0.062^{*}$ & $+0.052$ \\
 & DP-D & $+0.040$ & $+0.029$ & $+0.077^{*}$ & $+0.041$ & $+0.059^{*}$ \\
 & DP-P & $-0.006$ & $-0.019$ & $+0.024$ & $-0.021$ & $+0.007$ \\
\addlinespace[2pt]
gender & P-D & $-0.232$ & $-0.289$ & $-0.170$ & $-0.212$ & $-0.226$ \\
 & DP-D & $-0.119$ & $-0.113$ & $-0.113$ & $-0.045$ & $-0.081$ \\
 & DP-P & $+0.113$ & $+0.176$ & $+0.058$ & $+0.167$ & $+0.145$ \\
\addlinespace[2pt]
age group & P-D & $-0.401$ & $-0.467$ & $-0.416$ & $-0.416$ & $-0.427$ \\
 & DP-D & $-0.157$ & $-0.403$ & $-0.247$ & $-0.358$ & $-0.305$ \\
 & DP-P & $+0.245$ & $+0.064$ & $+0.168$ & $+0.058$ & $+0.122$ \\
\addlinespace[2pt]
region & P-D & $-0.743$ & $-0.731$ & $-0.758$ & $-0.719$ & $-0.730$ \\
 & DP-D & $-0.468$ & $-0.582$ & $-0.510$ & $-0.648$ & $-0.617$ \\
 & DP-P & $+0.276$ & $+0.149$ & $+0.247$ & $+0.071$ & $+0.113$ \\
\addlinespace[2pt]
race (white) & P-D & $-0.425$ & $-0.395$ & $-0.425$ & $-0.406$ & $-0.421$ \\
 & DP-D & $-0.043$ & $-0.278$ & $-0.061$ & $-0.306$ & $-0.239$ \\
 & DP-P & $+0.382$ & $+0.117$ & $+0.364$ & $+0.100$ & $+0.181$ \\
\addlinespace[2pt]
income (high) & P-D & $-0.323$ & $-0.330$ & $-0.380$ & $-0.299$ & $-0.300$ \\
 & DP-D & $-0.197$ & $-0.301$ & $-0.232$ & $-0.262$ & $-0.237$ \\
 & DP-P & $+0.125$ & $+0.029$ & $+0.148$ & $+0.037$ & $+0.063$ \\
\addlinespace[2pt]
\bottomrule
\end{tabular}
\caption{All condition contrasts in every model--platform cell: difference in
best-layer balanced accuracy, with Holm-adjusted permutation significance where
computed ($^{*}p<0.05$, $^{**}p<0.01$; the Holm family is the five
survey items, so demographic rows carry point differences without significance
marks). \scriptsize(eq)\normalsize\ marks DP$-$P pairs statistically equivalent under
TOST ($\pm 0.03$ margin).}
\label{tab:con-all}
\end{table*}


\section{Prompt Construction}
All four conditions share the survey-reasoning system prompt of the persona pipeline
we probe \citep{li2026spirit}. Because the identical prompt is used in every
condition, it cannot contribute to any between-condition contrast; we therefore
describe its content rather than reproduce it. The system prompt instructs the model
to answer survey questions as the person described by the provided profile, relying
strictly on that profile; to infer the most likely answer from the person's overall
characteristics when the profile does not speak directly to a question; to avoid
falling back on population base rates or stereotypes; to mark low confidence and
explain the uncertainty when the profile is uninformative; to ground each stated
reason in specific profile content rather than invented detail; and to emit one JSON
object per survey variable carrying a response value, its label, a
high/medium/low confidence, and a brief reason.

The user turn wraps a condition-specific profile block in a fixed frame: the persona
profile as JSON, then the narrative description, then an instruction to answer the
survey questions as that persona, based strictly on the profile, inferring the most
likely responses. The four conditions fill that frame as follows.

\begin{itemize}
\item \textbf{B}: an empty profile and the narrative ``No profile information is
available.'' Identical for every respondent; the no-information floor.
\item \textbf{D}: the profile JSON contains a single \texttt{demographics} field
whose description is the self-reported-attribute sentence, and the same sentence is the
narrative: ``This person is \{age\} years old, \{male$\mid$female\}, \{White
(non-Hispanic) $\mid$ Black (non-Hispanic) $\mid$ Other (non-Hispanic) $\mid$
Hispanic $\mid$ Two or more races (non-Hispanic)\}, household income: \{one of seven brackets from
`Less than \$25{,}000' to `\$150{,}000 or more'\}, living in \{Northeast $\mid$
Midwest $\mid$ South $\mid$ West\}.''
\item \textbf{P}: the SPIRIT persona's structured profile JSON (personality, world
beliefs, values, expressed opinions, meta) plus its narrative paragraph. No self-reported attribute is provided; the synthesis pipeline saw only the respondent's posts.
\item \textbf{DP}: the persona profile JSON with the \texttt{demographics} field
injected, and the self-reported-attribute sentence prepended to the persona narrative.
\end{itemize}

States are recorded at the last prompt token after applying each model's chat
template with a generation prompt, batch size 4, maximum length 8192 tokens, bf16
compute, stored in float32 (Gemma's upper-layer massive-activation channels overflow
fp16). A synthetic persona example with the exact field structure will accompany the
code released with the paper; real personas cannot be shared (see Ethics).

\section{Probe Targets and Statistical Protocol}
Table~\ref{tab:targets} lists every main-text probe target with its survey variable,
valid $N$ (after dropping refused/not-asked codes), class count, and chance level.
Item non-response explains the smaller political-item samples: ideology drops
respondents who declined the 7-point placement, vote choice conditions on 2020
voters.

\begin{table}[t]
\centering\small
\begin{tabular}{lccc}
\toprule
Target & $N$ & classes & chance \\
\midrule
ideology (lib vs cons) & 644 & 2 & 0.50 \\
2020 vote choice & 713 & 2 & 0.50 \\
2020 turnout & 835 & 2 & 0.50 \\
self-rated health & 895 & 2 & 0.50 \\
political interest & 895 & 2 & 0.50 \\
gender & 895 & 2 & 0.50 \\
age group & 895 & 3 & 0.33 \\
region & 895 & 4 & 0.25 \\
race (white) & 895 & 2 & 0.50 \\
income (high) & 895 & 2 & 0.50 \\
\bottomrule
\end{tabular}
\caption{Probe targets: valid $N$, class count, and chance level
(Gemma-3-27B/Twitter cell; other cells inherit the same definitions).}
\label{tab:targets}
\end{table}

Every probe is a pipeline of per-dimension standardization, PCA to 100 components
(fit without labels), and $\ell_2$-regularized logistic regression ($C=0.5$, up to
1000 iterations, balanced class weights) under 5-fold stratified cross-validation;
all reported numbers are computed from out-of-fold predictions. For a binary target, the logistic regression minimizes
\begin{equation}
\frac{1}{2}\|w\|^2 + C\sum_{i=1}^{n}\omega_{y_i}
\log\bigl(1+\exp(-y_i(w^\top z_i+b))\bigr)
\end{equation}
over $w$ and $b$, where $z_i$ is the PCA-reduced representation of respondent $i$,
$y_i\in\{-1,+1\}$ is that respondent's class, $\omega_y=n/(2n_y)$ weights each class
by the inverse of its size $n_y$ among the $n$ training respondents, and $C=0.5$.
For the targets with more than two classes (age group and region), the loss is the
multinomial cross-entropy with the same class weighting and the same penalty. Probing evaluates 16
evenly spaced layers of each model's depth. For each contrast family (P$-$D, DP$-$D,
DP$-$P) the comparison layer is selected by mean balanced accuracy \emph{across
conditions}, so no layer is chosen to favor one condition. Differences are estimated
with a cluster bootstrap over respondents (2000 resamples) and tested with a paired
permutation test (2000 permutations); within each contrast family we Holm-correct
across the five survey items. TOST uses a $\pm 0.03$ balanced-accuracy margin.
Hyperparameters (PCA dimension, $C$, fold count) were fixed once for all conditions
and cells and never tuned per condition, so probe capacity is condition-symmetric by construction.
Before probing, and without using labels, we divide each hidden dimension by its
standard deviation pooled over all respondents and the four conditions. For every
reported contrast, the probe's standardization, its PCA to 100 components and its
logistic regression are fit on the training data of each of the five folds, and each
respondent's prediction comes from the fold in which that respondent was held out.
The descriptive layer curves of Figure~\mainref{fig:layers} in the main text use a PCA fit without labels on all
respondents. From these curves we select as the comparison layer the layer whose
balanced accuracy, averaged over the conditions, is highest. We make this selection
once and do not repeat it inside the bootstrap, so the confidence intervals do not
include the uncertainty of the selection. Table~\ref{tab:layers} reports all 16
probed layers with the probe fit inside the folds, so a reader can check that the
P$-$D contrast does not depend on the selected layer. P$-$D is positive at all 16
layers. Its 95\% interval excludes zero at all 16 layers for ideology and at 13 of 16
layers for vote choice, where the exceptions are layers 6, 10 and 14.
\begin{table*}[t]
\centering\small
\begin{tabular}{llcccc}
\toprule
Item & Layer & D & P & DP & P$-$D [95\% CI] \\
\midrule
Ideology & 2 & $0.547$ & $0.608$ & $0.620$ & $0.061$ $[0.010, 0.117]$ \\
 & 6 & $0.535$ & $0.609$ & $0.623$ & $0.074$ $[0.020, 0.126]$ \\
 & 10 & $0.582$ & $0.650$ & $0.673$ & $0.069$ $[0.019, 0.120]$ \\
 & 14 & $0.636$ & $0.692$ & $0.695$ & $0.056$ $[0.006, 0.105]$ \\
 & 18 & $0.647$ & $0.742$ & $0.712$ & $0.096$ $[0.051, 0.142]$ \\
 & 22 & $0.619$ & $0.750$ & $0.750$ & $0.130$ $[0.081, 0.179]$ \\
 & 26 & $0.598$ & $0.728$ & $0.727$ & $0.130$ $[0.084, 0.176]$ \\
 & 30 & $0.621$ & $0.732$ & $0.695$ & $0.111$ $[0.064, 0.158]$ \\
 & 34 & $0.634$ & $0.703$ & $0.701$ & $0.069$ $[0.023, 0.117]$ \\
 & 38 & $0.611$ & $0.708$ & $0.693$ & $0.097$ $[0.045, 0.144]$ \\
 & 42 & $0.600$ & $0.717$ & $0.696$ & $0.117$ $[0.069, 0.167]$ \\
 & 46 & $0.604$ & $0.700$ & $0.686$ & $0.096$ $[0.048, 0.143]$ \\
 & 50 & $0.607$ & $0.698$ & $0.708$ & $0.090$ $[0.044, 0.138]$ \\
 & 54 & $0.598$ & $0.707$ & $0.700$ & $0.109$ $[0.062, 0.157]$ \\
 & 58 & $0.610$ & $0.703$ & $0.700$ & $0.093$ $[0.045, 0.142]$ \\
 & 62 & $0.595$ & $0.702$ & $0.703$ & $0.107$ $[0.060, 0.154]$ \\
\midrule
Vote choice & 2 & $0.550$ & $0.627$ & $0.624$ & $0.077$ $[0.025, 0.126]$ \\
 & 6 & $0.552$ & $0.602$ & $0.650$ & $0.050$ $[-0.002, 0.101]$ \\
 & 10 & $0.578$ & $0.617$ & $0.661$ & $0.039$ $[-0.012, 0.090]$ \\
 & 14 & $0.601$ & $0.642$ & $0.696$ & $0.042$ $[-0.008, 0.092]$ \\
 & 18 & $0.618$ & $0.681$ & $0.707$ & $0.064$ $[0.015, 0.113]$ \\
 & 22 & $0.625$ & $0.722$ & $0.725$ & $0.097$ $[0.051, 0.144]$ \\
 & 26 & $0.580$ & $0.704$ & $0.697$ & $0.124$ $[0.075, 0.175]$ \\
 & 30 & $0.599$ & $0.726$ & $0.697$ & $0.127$ $[0.084, 0.175]$ \\
 & 34 & $0.593$ & $0.700$ & $0.693$ & $0.106$ $[0.061, 0.154]$ \\
 & 38 & $0.592$ & $0.681$ & $0.674$ & $0.089$ $[0.041, 0.134]$ \\
 & 42 & $0.608$ & $0.701$ & $0.662$ & $0.093$ $[0.044, 0.142]$ \\
 & 46 & $0.600$ & $0.677$ & $0.677$ & $0.078$ $[0.029, 0.128]$ \\
 & 50 & $0.582$ & $0.688$ & $0.669$ & $0.106$ $[0.055, 0.155]$ \\
 & 54 & $0.568$ & $0.702$ & $0.685$ & $0.135$ $[0.084, 0.186]$ \\
 & 58 & $0.593$ & $0.697$ & $0.702$ & $0.104$ $[0.056, 0.151]$ \\
 & 62 & $0.583$ & $0.695$ & $0.678$ & $0.113$ $[0.063, 0.161]$ \\
\bottomrule
\end{tabular}
\caption{Balanced accuracy at each of the 16 probed layers (Gemma-3-27B, Twitter), using the same probe as the reported contrasts (standardization, PCA and logistic regression fit inside each training fold). The last column gives the persona-minus-demographics difference with a 95\% respondent-bootstrap interval.}
\label{tab:layers}
\end{table*}


\section{Measuring Which Attributes a Persona Mentions}
We record that a persona mentions a political leaning when its text matches a
case-insensitive pattern list covering ideology labels (liberal, conservative,
progressive, left/right-leaning, left/right-wing, far-left/right), parties and
movements (Democrat, Republican, GOP, libertarian, socialis-, MAGA), politician names
(Trump, Biden, Harris, Kamala, Obama), politicized issues (pro-life, pro-choice, gun
control, abortion, immigration policy), voting phrases (voted for/against, voting
record, political party), and the terms partisan, ideolog-, and politically. Each
pattern matches at the start of a word, so inflected forms such as ``conservatives''
and ``Democrats'' also match. By this measure, 628 of the 895 personas (70\%) mention a
political leaning and 267 (30\%) mention none. Age, region, and gender mention rates in personas are measured analogously with attribute-specific patterns (ages and age phrases; US state and region names; gendered nouns). The posts and the survey answers cover about the same period: the ideology item was fielded between January 2022 and July 2025 (median October 2024), and the median post history ends in November 2024.

\section{Verbosity and Decomposition Controls, Quantified}
Table~\ref{tab:confound} reports the full verbosity control. Length alone is weakly
informative for ideology (balanced accuracy $0.58$, against $0.73$ from the representation at the same layer, layer 20), consistent with politically engaged users writing
longer personas ($r=0.12$ between length and ideology), and near chance elsewhere.
Residualizing every representation dimension on persona length changes balanced
accuracy by at most $0.013$ in absolute value on any target, and residualization raises balanced accuracy on two of seven targets (turnout and health), the pattern expected from noise rather than a length channel.

\begin{table}[t]
\centering\small
\begin{tabular}{lcccc}
\toprule
Target & len only & repr. & residualized & $\Delta$ \\
\midrule
ideology & 0.576 & 0.725 & 0.713 & $-0.011$ \\
vote choice & 0.555 & 0.696 & 0.683 & $-0.013$ \\
turnout & 0.544 & 0.596 & 0.605 & $+0.009$ \\
health & 0.475 & 0.530 & 0.543 & $+0.013$ \\
pol.\ interest & 0.512 & 0.634 & 0.630 & $-0.004$ \\
region & 0.233 & 0.260 & 0.257 & $-0.003$ \\
income & 0.544 & 0.688 & 0.675 & $-0.013$ \\
\bottomrule
\end{tabular}
\caption{Verbosity control (persona condition, Gemma-3-27B/Twitter): balanced
accuracy from prompt length alone, from the representation, and from the
representation after residualizing every dimension on length; $\Delta$ is the change
due to residualization.}
\label{tab:confound}
\end{table}

\paragraph{Geometric decomposition.} The persona-induced shift
$v_{\mathrm{sp}}=h_P-h_B$ was decomposed into a component aligned with the
demographic shift $v_{\mathrm{demo}}=h_D-h_B$ and an orthogonal residual. For
respondent $i$ at layer $l$, $v_{\mathrm{sp}}$ and $v_{\mathrm{demo}}$ are that
respondent's two shifts at that layer, and
$\hat d=v_{\mathrm{demo}}/\|v_{\mathrm{demo}}\|$ is the unit vector along the
demographic shift. The residual fraction $r_i$ is the fraction of the length of the
persona-induced shift that is orthogonal to the respondent's own demographic shift:
\begin{equation}
r_i=\frac{\|v_{\mathrm{sp}}-(v_{\mathrm{sp}}\cdot\hat d)\,\hat d\|}{\|v_{\mathrm{sp}}\|}.
\end{equation}
We average $r_i$ over respondents at each layer. The floor is the same average computed
after we pair the respondents' $v_{\mathrm{sp}}$ with their $v_{\mathrm{demo}}$ under a random permutation of respondents. This value is a floor because it is the residual fraction expected when the demographic shift is unrelated to the specific respondent's persona shift. The residual fraction matches the floor at every layer, with means of $0.88$ against $0.88$ after standardization and $0.83$ against $0.83$ before it, so the aligned component is no more aligned with a respondent's own demographic shift than with a
random respondent's, and probing is the appropriate instrument.

\section{Behavioral Link, Per Item}
The main text reports the pooled political AUC ($0.66$). Table~\ref{tab:behavior}
gives the per-item detail: for each survey item, the persona pipeline's behavioral
accuracy, the AUC with which the probe's out-of-fold confidence in the true answer
predicts behavioral correctness, and the correctness gap between the top and bottom thirds by decodability. The link is strongest exactly where the representational
signal is strongest (vote choice, turnout) and absent where decoding is weak
(health), the selectivity expected if probe confidence and generated answers draw on
the same encoded content.

\begin{table}[tb]
\centering\small
\begin{tabular}{lcccc}
\toprule
Item & behav.\ acc & AUC & top vs bottom terc. \\
\midrule
ideology & 0.33 & 0.62 & $0.45$ vs $0.23$ \\
vote choice & 0.64 & 0.74 & $0.87$ vs $0.42$ \\
turnout & 0.80 & 0.73 & $0.93$ vs $0.64$ \\
health & 0.40 & 0.53 & $0.42$ vs $0.37$ \\
pol.\ interest & 0.40 & 0.63 & $0.53$ vs $0.29$ \\
\bottomrule
\end{tabular}
\caption{Per-item behavioral link (persona condition, Gemma-3-27B/Twitter):
generation accuracy of the persona pipeline, AUC of probe decodability predicting
per-respondent correctness, and behavioral accuracy in the top vs bottom third by decodability.}
\label{tab:behavior}
\end{table}

A persona that mentions a political leaning may make the true answer both easier to
decode and easier to generate, so political expressiveness alone could produce this
link. We therefore split the ideology and vote-choice items, pooled into 1,357 rows
with one row per respondent and item, by whether the persona mentions a political
leaning, using the indicator of Appendix~D. The 339 rows from personas that mention no leaning have a behavioral accuracy of $0.19$, and the 1,018 rows from personas that mention one have a behavioral accuracy of $0.59$. Among respondents whose
personas mention no leaning, decodability predicts correctness with AUC $0.75$ (95\% CI $[0.67, 0.82]$). Among respondents whose personas mention one, the AUC is $0.62$ ($[0.58, 0.66]$). In a logistic regression of correctness on decodability with the
mention indicator as a covariate, the coefficient on decodability is $1.65$ (95\% CI $[1.23, 2.07]$). All intervals come from a bootstrap over respondents, and the
generated answers come from the same Gemma-3-27B run whose persona representations we
probe. The association between decodability and correctness is therefore present
within both groups of respondents.

\section{Full-Battery Sweep and Cross-Demographic Inference}
The main text probes ten confirmatory targets. Because the profile-conditioned
representation is question-independent, every usable item in the survey battery can be
probed from the same states at no additional model cost. Applying uniform inclusion
rules to all 100 candidate columns (valid $N \geq 300$; minority class $\geq 10\%$;
ordinals with more than five levels median-split; administrative and date variables
excluded) retains 29 columns, two of which repeat another column value for value (party identification repeats ideology), leaving 27 distinct targets; the 71 exclusions are dominated by low-prevalence
items such as individual mental-health diagnoses, for which balanced accuracy is
unstable. Three findings extend the main results (Gemma-3-27B/Twitter; the
no-profile floor B is at exactly $0.000$ above chance on all 29 targets). These comparisons use each condition's best layer.

First, demographic conditioning infers demographics it is never given. Nine
unstated socio-demographic attributes are decodable from the D representation above
chance, and D exceeds P on all nine: education (college attainment, $+0.25$ vs
$+0.19$ for P), marital status ($+0.23$ vs $+0.15$), homeownership ($+0.18$ vs
$+0.12$), employment status ($+0.19$ vs $+0.11$), children at home ($+0.16$ vs
$+0.09$), housing type ($+0.13$ vs $+0.07$), household size ($+0.12$ vs $+0.07$),
presence of other adults ($+0.12$ vs $+0.07$), and metro residence ($+0.09$ vs
$+0.07$); B is at exactly $0.000$ on all nine. None of these appear in the D
paragraph. The stated-attribute ceiling of Appendix~A is therefore not the whole
story: conditioning on five attributes installs a correlated socio-demographic
profile, presumably via population associations (a 70-year-old is retired; income
and age predict homeownership and household composition). The persona side of these
numbers is also a privacy observation: education is recoverable from the persona
representation at $+0.19$ (balanced accuracy $0.69$) although personas do not state
it, extending the age/gender leakage finding of the main text to attainment.

Second, the dissociation generalizes as a gradient. Persona conditioning leads on belief and identity items: religious attendance ($+0.12$ vs $+0.07$), a vaccine-attitude item ($+0.11$ vs $+0.03$), and
religion ($+0.11$ vs $+0.07$). Demographic conditioning leads on life-circumstance
items that are near-deterministic in the stated attributes: retired ($+0.31$ vs
$+0.16$), student ($+0.20$ vs $+0.14$), and household savings ($+0.23$ vs $+0.14$).
The regimes divide the questionnaire by content type, what a respondent thinks
(persona) versus their material circumstances (demographics), rather than by our
choice of ten items. Full per-item results will be provided as
\texttt{battery\_long.csv} with the code released with the paper.

\begin{figure}[t]
\centering
\includegraphics[width=\columnwidth]{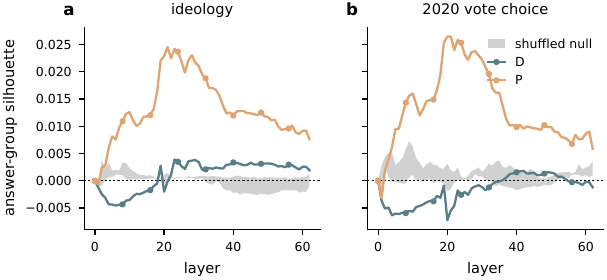}
\caption{Divergence of respondents' self-reported answer groups across layers
(Gemma-3-27B/Twitter). Silhouette of liberal-vs-conservative ideology groups (a) and
2020 vote-choice groups (b) on PCA-20 projections of per-layer states; the gray band
is a shuffled-label null. Under persona conditioning (P) group separation emerges in
the lower-middle network, peaks mid-network, and remains above the null to the final
layers. Under demographic conditioning (D) separation is far weaker: at most $0.004$
for ideology, slightly above the null from layer 19 on, against a P peak of $0.025$, and
barely above the null for vote choice. This is the layer-resolved geometric counterpart of the paper's claim that for
attitudes under D there is little signal to collapse, whereas P installs it and it
survives to the layers where answers are generated.}
\label{fig:diversity}
\end{figure}

The same contrast is visible geometrically (Figure~\ref{fig:diversity}): the
divergence-vs-flatness pattern complements the layer-wise decodability curves of the
main text and the diversity-collapse account of \citet{wang2026psii}, without
reproducing their intervention.

\section{Probe Sensitivity}
Per-dimension standardization is required because a small set of high-magnitude
channels otherwise dominates distances and PCA (the same massive-activation channels
that force float32 storage); without it, upper-layer probe curves are noisier but
the qualitative ordering of conditions is unchanged. All probe hyperparameters (100
PCA components, $C=0.5$, 5 folds) were fixed a priori, identically for every
condition, target, layer, and model cell, and never tuned; any capacity limitation
of this fixed probe therefore applies symmetrically to all conditions, which is what
the between-condition contrasts require. Balanced class weights matter only for the
rarer classes (turnout, race), where unweighted probes inflate majority-class
accuracy.

\section{Text and Tabular Baselines}
To measure how much of each probe's accuracy is available in the text the model
receives, we trained two classifiers directly on the conditioning texts. The first
classifier uses TF-IDF features of the persona text, with at most 5,000 unigram and
bigram features, each appearing in at least three personas. The second classifier uses the five self-reported demographic attributes of condition D: age, standardized, with a missing age replaced by the median over all respondents, and gender, race, income and region, one-hot coded. Both are logistic regressions with balanced class weights, fit in the same
respondents and inside the same five folds as the probes. Table~\ref{tab:baselines-app}
reports their out-of-fold balanced accuracy beside the probes. No probe differs
significantly from its matching classifier. The persona-text classifier exceeds the
demographics classifier by $0.115$ for ideology ($p<0.001$) and $0.090$ for vote choice
($p=0.001$), which is about the same size as the difference between the persona and
demographic probes. The persona text therefore already contains the attitude
information that separates the two probes. Probing also measures three things that
require the hidden states: decodability under the combined condition DP, its profile
across layers, and its link to the model's generated answers.

\begin{table*}[t]
\centering
\small
\begin{tabular}{lcc}
\toprule
Predictor & Ideology ($n=644$) & Vote choice ($n=713$) \\
\midrule
Demographic probe (D)          & $0.647$ $[0.610, 0.683]$ & $0.625$ $[0.587, 0.661]$ \\
Classifier on five demographics & $0.632$ $[0.593, 0.670]$ & $0.656$ $[0.620, 0.690]$ \\
\midrule
Persona probe (P)              & $0.742$ $[0.707, 0.775]$ & $0.722$ $[0.689, 0.756]$ \\
Classifier on persona text     & $0.748$ $[0.714, 0.782]$ & $0.746$ $[0.713, 0.779]$ \\
\midrule
\multicolumn{3}{l}{\emph{Paired differences}} \\
D probe minus demographics classifier & $+0.014$ ($p=0.41$) & $-0.031$ ($p=0.06$) \\
P probe minus persona-text classifier & $-0.006$ ($p=0.78$) & $-0.024$ ($p=0.20$) \\
Persona-text minus demographics classifier & $+0.115$ ($p<0.001$) & $+0.090$ ($p=0.001$) \\
\bottomrule
\end{tabular}
\caption{Balanced accuracy of each probe and of a logistic regression trained directly
on the matching conditioning text, in the same respondents and folds. Brackets give 95\%
intervals from a bootstrap over respondents. Paired differences are tested with a
respondent bootstrap and a sign-flip permutation test.}
\label{tab:baselines-app}
\end{table*}


\end{document}